\documentclass[conference]{IEEEtran}
\usepackage{amsmath,amssymb,graphicx,booktabs,microtype,url,enumitem,stfloats}
\makeatletter
\renewcommand\section{\@startsection{section}{1}{\z@}{1.5ex}{0.7ex}{\normalfont\normalsize\centering\scshape}}
\renewcommand\subsection{\@startsection{subsection}{2}{\z@}{1.5ex}{0.7ex}{\normalfont\normalsize\itshape}}
\makeatother
\providecommand{\AuthorCell}[4]{\begin{tabular}[t]{@{}c@{}}%
    {\fontsize{11}{13.5}\selectfont #1}\\[-1.5pt]{\fontsize{10}{12}\selectfont\itshape #2}\\{\fontsize{10}{12}\selectfont #3}\\{\fontsize{10}{12}\selectfont #4}%
    \end{tabular}}
\title{FreshDebt: Freshness-Aware Scheduling for\\Shared Feature Pipelines}
\author{\IEEEauthorblockN{\begin{tabular*}{0.99\textwidth}{@{\extracolsep{\fill}}cccc@{}}
\AuthorCell{Lu Yi}{Google LLC}{Mountain View, USA}{annabelyi@google.com} &
\AuthorCell{Gangzhen Qian}{Google LLC}{Mountain View, USA}{irisqian@google.com} &
\AuthorCell{Kainan Zhou}{Google LLC}{Mountain View, USA}{zhoumark@google.com} &
\AuthorCell{Linhan Yang}{DaoBrew AI, Inc}{Bellevue, WA, USA}{lyang@daobrew.ai} \\ \noalign{\vskip 7pt}
\AuthorCell{Yiming Zhang}{DaoBrew AI, Inc}{San Francisco, CA, USA}{neo@daobrew.ai} &
\AuthorCell{Tao Zhou}{Independent Researcher}{Sammamish, WA, USA}{545zhou@gmail.com} &
\AuthorCell{Hang Zong}{Independent Researcher}{Los Angeles, CA, USA}{charliezong18@gmail.com} &
\AuthorCell{Qianru Lao}{Harvard University}{Cambridge, USA}{estherbear17@gmail.com}
\end{tabular*}}}
\begin{document}
\maketitle
\AddToHookNext{shipout/foreground}{%
  \put(48bp,-750bp){%
    \parbox[t]{516bp}{\fontsize{8}{9.2}\selectfont\raggedright
      \textcopyright\ 2026 IEEE. Personal use of this material is permitted.
      Permission from IEEE must be obtained for all other uses, in any current or
      future media, including reprinting/republishing this material for advertising
      or promotional purposes, creating new collective works, for resale or
      redistribution to servers or lists, or reuse of any copyrighted component
      of this work in other works.}}%
}

\begin{abstract}
When feature updates compete for a worker, the shorter task may refresh one output while the longer task feeds several. FreshDebt ranks ready tasks by the overdue age they could remove at estimated local completion. It discounts each gain by the distance to the affected output, divides the sum by estimated task cost, and gives priority to tasks that have waited too long. In a replay of Texas housing sales with synthetic bursts, FreshDebt cut integrated freshness debt by 54.6\% relative to shortest-job-first (SJF) with the same wait guard. Mean absolute forecast error was 1.45\% above the fresh-input reference for FreshDebt and 1.43\% for base SJF. FreshDebt also incurred less mean debt than SJF on eight equity-price series. On the housing trace, tighter targets favored a current-debt rule, and higher loads in the burst sweep favored base SJF.
\end{abstract}

\begin{IEEEkeywords}
MLOps, data pipelines, feature stores, freshness, DAG scheduling, controlled replay
\end{IEEEkeywords}

\section{Introduction}
In a feature pipeline, several outputs may depend on the same transformation. That reuse saves computation, but a delayed transformation can leave more than one output stale~\cite{sculley2015}. Platforms such as TensorFlow Extended coordinate transformation, training, and serving~\cite{baylor2017}.

Consider two tasks waiting for one worker. The first can publish a fast-moving feature immediately. The second computes a rolling window needed by both a forecast and a longer-term summary. Finishing the window publishes neither output, yet postponing it may cause both to miss their freshness targets. Such dependencies complicate the maintenance of production data pipelines~\cite{polyzotis2018}.

We fix the directed acyclic graph (DAG) and worker pool and ask which ready task should run next. Each materialized output, or sink, has a soft freshness service-level objective (SLO). FreshDebt gives upstream work credit when a reachable sink could cross its SLO while the task runs. All inputs to the score are available at dispatch. We isolate the effect of lookahead by evaluating the same score again at dispatch time.

RQ1 asks how much debt dispatch order can prevent once work queues up. RQ2 asks which decisions change with lookahead, fallback, and a waiting guard. RQ3 asks how far the result carries across workloads, topologies, SLOs, and loads.

\section{Background and Related Work}
\subsection{Feature-Store Planning and Maintenance}
Liu et al. optimize joins, reuse, and physical layout when building feature pipelines~\cite{liu2023}. At dispatch, those choices are already fixed. RALF schedules feature-key refreshes using downstream error feedback~\cite{wooders2023}. In our forecast, a label arrives only after three more source observations. Comparing RALF on these data would require a delayed-feedback policy and a mapping from each key refresh to its shared tasks. We report no RALF measurements.

Scheduling dependent updates for freshness predates feature stores. Golab et al. minimize priority-weighted staleness across warehouse views~\cite{golab2012}. Bateni et al. study total staleness and update stretch under processor-speed assumptions~\cite{bateni2011}. A soft SLO changes which updates deserve attention: age can grow at a sink for some time before it incurs any penalty.

\subsection{Freshness and Scheduling}
Age of Information measures time since the generation of the latest delivered update~\cite{kaul2012}. Our objective applies a threshold to this age, one example of a nonlinear age penalty~\cite{yates2021}.

Earliest-deadline-first (EDF) ranks jobs by deadline~\cite{liu1973}. The heterogeneous earliest-finish-time algorithm uses an upward rank to prioritize long remaining paths~\cite{topcuoglu2002}. We test this ranking step on ready tasks with identical workers and zero communication cost. A leaf's rank is its estimated cost. A parent's rank is its cost plus the largest child rank. We dispatch the highest ready rank, breaking ties by ready time and identifier, with the same wait guard as FreshDebt (Table~\ref{tab:transfer}).

MSPipe exploits bounded training-state staleness in temporal graph neural networks~\cite{sheng2024}. Multi-rate task-chain scheduling can enforce hard age bounds through periodic offsets~\cite{hoffmann2026}. Our setting allows a target to be missed and charges for the size and duration of the miss.

\section{Problem Formulation}
Let $G=(V,E)$ be a feature DAG and $\mathcal{E}$ the entity set. Observation date $d_k$ identifies source version $k$, which replay maps to logical event time $\tau_k=5k$ minutes. Scheduler time $t$ advances with arrivals and completions; this separation of logical event time from processing progress follows standard event-time semantics~\cite{akidau2015}. Version $k$ instantiates one task $j=(v,e,k)$ per operator $v$, with source time $\tau_j=\tau_k$. Versions may overlap, but a task becomes ready only after all same-version parents complete. Up to $W$ tasks run concurrently.

Payload $P_{e,k}$ is immutable and uses source history ending at $d_k$. For sink $s$, $c_{e,s}$ is the committed version index and \mbox{$m_{e,s}=\tau_{c_{e,s}}$} its source-time watermark. The tuple $(c_{e,s},m_{e,s},P_{e,c_{e,s},s})$ moves atomically to a newer version; obsolete completions cannot replace its watermark or values. A query may combine different committed versions across sinks, but all dynamic columns from one sink come from the same tuple.

Sink $s$ has freshness target $L_s$. Following the age-of-information view~\cite{kaul2012}, we define normalized age and debt as
\begin{equation}
A_{e,s}(t)=\frac{t-m_{e,s}(t)}{L_s},\qquad
D_{e,s}(t)=\max\{0,A_{e,s}(t)-1\}.
\end{equation}
\emph{Freshness debt} is normalized age in excess of one. A particular output's value $D_{e,s}$ is its \emph{sink debt}. \emph{Current debt} uses the watermark and time at dispatch. \emph{Projected descendant debt} uses that watermark at an estimated future time for each reachable sink.

For a 20-minute target and watermark 0, a query at minute 25 sees debt $5/20=0.25$. Publishing a version stamped 10 brings the age down to 15 minutes and clears the debt. Completing one of the sink's parents leaves the old watermark in place.

Integrated freshness debt (IFD) averages debt over entities, the sink set $\mathcal{S}$, and replay horizon $T$:
\begin{equation}
\mathrm{IFD}=\frac{1}{|\mathcal{E}||\mathcal{S}|T}
\sum_{e\in\mathcal{E}}\sum_{s\in\mathcal{S}}\int_0^T D_{e,s}(t)\,dt.
\end{equation}
Raw IFD is compared only within a fixed population, SLO profile, and horizon. Violation time replaces $D$ with $\mathbf{1}[D>0]$. Forecast error is reported separately because equal sink weights need not match model utility.

The scheduling objective is
\begin{equation}
\min_{\pi\in\Pi}\ \mathbb{E}[\mathrm{IFD}_{\pi}],
\end{equation}
where $\Pi$ is the set of causal, work-conserving, non-preemptive policies. When a worker becomes idle, $\pi$ selects from tasks whose source has arrived and whose parents have finished. It sees committed watermarks and service estimates. It cannot observe future service draws or forecast labels. The expectation holds the input trace fixed and varies service times. FreshDebt is a heuristic for (3) with no optimality guarantee.

\section{FreshDebt Scheduler}
\begin{figure*}[t]
\centering
\includegraphics[width=.88\textwidth]{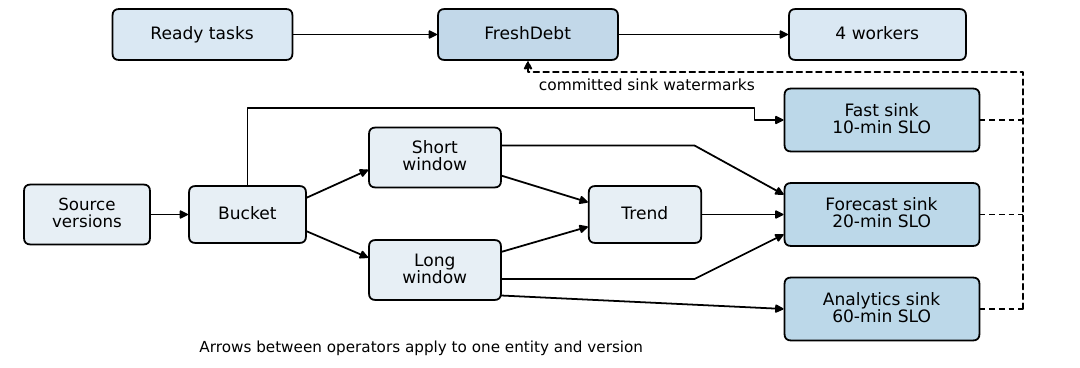}
\caption{The shared feature pipeline and its FreshDebt dispatcher.}
\label{fig:dag}
\end{figure*}

In Fig.~\ref{fig:dag}, the long-window task can advance two sinks even though finishing it updates neither watermark. Each source version creates seven tasks, and all versions share four workers. Solid arrows show dependencies between operators. After the long window finishes, analytics can publish when its own task completes. Forecast must also wait for the short window and trend. The dashed return path carries the timestamp of the newest published version to the dispatcher.

For ready task $j$, let $\mathcal{S}(j)$ be its reachable sinks and $h_{j,s}$ the number of edges on the longest directed path from $j$'s operator to $s$; a sink includes itself with $h=0$. Freeze the watermarks observed at $t$. With candidate $m'_{e,s}=\max(m_{e,s},\tau_j)$, define potential debt reduction at evaluation time $u$:
\begin{equation}
B_j(u)=\sum_{s\in\mathcal{S}(j)}
\frac{[D_{e,s}(u;m_{e,s})-D_{e,s}(u;m'_{e,s})]_+}{1+h_{j,s}}.
\end{equation}
Here $D(u;m)=\max\{0,(u-m)/L_s-1\}$. FreshDebt uses
\begin{equation}
E_j(t)=\frac{B_j(t+\hat c_j)}{\max(\hat c_j,10^{-12})},
\end{equation}
where $\hat c_j$ is estimated service. The exact zero-lookahead control uses $B_j(t)$ with the same cost normalization and control logic. Neither rule observes realized service.

Consider that long-window task at $t=19$ with $\tau_j=5$ and $\hat c_j=2$. Suppose forecast and analytics still have watermark 0. At minute 21 the forecast is one minute overdue. Its contribution to $B_j$ is $(1/20)/(1+2)=1/60$, using the longer route through trend. Analytics is within its 60-minute target. The score is therefore $E_j=1/120$. A one-minute fast-sink task with watermark 10 reaches its 10-minute target exactly at completion and scores zero. With just these two ready and neither past its guard threshold, the window runs first.

The hop discount is a heuristic. At a join, another parent may still be running. Two versions may also earn credit against the same old watermark before either publishes. Equation~(4) cannot assign either task an end-to-end gain.

\noindent\textbf{Algorithm 1. Dispatch to an idle worker.}
Let $q_j$ be the time task $j$ entered the ready set $R$. Its guard threshold is $g_j=3\min_{s\in\mathcal S(j)}L_s$.
\begin{enumerate}[leftmargin=1.25em,itemsep=1pt,topsep=2pt,parsep=0pt]
\item Process completions at time $t$, publish newer sink versions, release eligible children, then enqueue arrivals.
\item For each $j\in R$, compute $B_j=B_j(t+\hat c_j)$, $E_j$ from (5), and relative wait $w_j=(t-q_j)/g_j$.
\item If any $w_j>1$, take the largest $(w_j,-q_j,id_j)$. Otherwise, if all $B_j$ are zero, take the smallest $(\hat c_j,q_j,id_j)$ (SJF). In all other cases take the largest $(E_j,B_j,-q_j,id_j)$.
\item Remove that task from $R$ and start it. Repeat steps 2--4 while both an idle worker and a ready task remain.
\end{enumerate}
Tuples are compared left to right, with a stable task identifier $id_j$ breaking ties. The guard can override a positive score. Scoring one dispatch costs $O(|R|\bar d)$ with cached reachability, where $\bar d$ is the mean number of reachable sinks per ready task.

\section{Evaluation}
Within each replay, all policies see the same arrivals, graph, and task service draws. We measure debt between publications and use a fixed forecaster to check what the housing application sees at query time.

\subsection{Trace, Prediction, and Time Semantics}
The public \texttt{txhousing} snapshot contains 8,602 monthly rows, 8,034 of which report sales~\cite{wickham2026}. We require complete monthly sales records over January 2000--July 2015, then select the top 20 areas by cumulative sales through January 2010. The underlying series are attributed to the Texas Real Estate Research Center~\cite{trerc2026}. This full-window completeness filter limits representativeness. Each source month maps to five logical replay minutes, not five physical minutes.

Training feature dates span January 2001--January 2010, validation feature dates May 2010--January 2012, and test feature dates May 2012--April 2015; labels extend through July 2015. The validation interval is excluded from the reported fit and parameter selection. The target is $y_{e,k}=\frac{1}{3}\sum_{h=1}^{3}x_{e,k+h}$. We use a fixed histogram gradient-boosted regressor from scikit-learn~\cite{pedregosa2011}. At each query, dynamic columns read the latest committed version of their own sink, while calendar features use query time.

Stale-policy and oracle rows share entity, query date, and target. Mean absolute error (MAE) equally weights the 720 entity-time rows, and $\Delta\mathrm{MAE}_{\pi}=100(\mathrm{MAE}_{\pi}/\mathrm{MAE}_{\mathrm{fresh}}-1)$. The first of 36 test timestamps initializes all sinks, and each query occurs one source interval after its timestamp. The remaining 35 versions generate $35\times20\times7=4{,}900$ tasks; one drain interval adds evaluation time but no arrivals. Fast publishes \{value, lag1\}, forecast \{short mean, trend\}, and analytics \{long mean, lag12\}. At equal simulator time, completions publish first, children are released, arrivals are enqueued, idle workers dispatch repeatedly, and state is then sampled.

\begin{table}[t]
\caption{Operator costs and dependencies. B, S, L, and T denote bucket, short window, long window, and trend.}
\label{tab:cost}
\centering\footnotesize
\begin{tabular}{l l l c c}
\toprule
Node & Parents & Output / payload & $b_v$ & $w_v$\\
\midrule
Bucket & -- & bucketed source & 1.0 & .40\\
Short & B & 3-step mean & 4.0 & .20\\
Long & B & 12-step mean & 5.5 & .30\\
Trend & S,L & trend & .5 & .05\\
Fast & B & value, lag1 & .6 & .05\\
Forecast & S,L,T & short, trend & .9 & .05\\
Analytics & L & long, lag12 & .6 & .05\\
\bottomrule
\end{tabular}
\end{table}
\begin{table}[t]
\caption{Base Policy Scores, Fallbacks, and Wait Guards}
\label{tab:policy}
\centering\footnotesize
\begin{tabular}{l l c c}
\toprule
Policy & Task score / key & Fallback & Guard\\
\midrule
FIFO & earliest $q_j$ & -- & none\\
SJF & smallest $\hat c_j$ & -- & none\\
EDF & earliest $\tau_j+\min_{s\in\mathcal{S}(j)} L_s$ & -- & none\\
MaxAge & largest advancing-sink $A$ & FIFO & none\\
Static & $C_j(t)/\hat c_j$ & EDF & none\\
FreshDebt & $B_j(t+\hat c_j)/\hat c_j$ & SJF & $\gamma=3$\\
\bottomrule
\end{tabular}
\end{table}
\subsection{Cost Estimates, Baselines, and Tests}
For node $v$, entity $e$, and version $k$, the unperturbed scheduler-visible estimate is
\begin{equation}
\hat c_j=\alpha m_j b_v[1+w_v(r_{e,k}-1)],\qquad r_{e,k}\in[0.25,3].
\end{equation}
Here $r_{e,k}$ is the clipped ratio of source sales to the entity's training-prefix median, and $\tilde c_j=b_v[1+w_v(r_{e,k}-1)]$ is unscaled cost. Table~\ref{tab:cost} gives the coefficients. Nominal, sustained, and burst target loads $\rho$ are 0.70, 1.05, and 0.95. In the burst regime, $m_j=4$ when the version phase $k\bmod24$ lies in $[7,10)$ or $[17,20)$; otherwise $m_j=1$. Offline scale $\alpha=\rho WT/\sum_jm_j\tilde c_j$ calibrates the full workload. Source values, phase, and $\alpha$ are available before dispatch. Realized service is $c_j=\hat c_jZ_{j,z}$, where $Z$ is a task-and-seed keyed mean-one lognormal draw ($\sigma=0.2$). Each task has the same realized service under every policy; at dispatch, only its estimate is observed.

Table~\ref{tab:policy} defines the base policies, including first-in-first-out (FIFO). Static Debt/Cost uses a distinct current-debt score, with $a_{j,s}=[\tau_j-m_{e,s}]_+$:
\begin{equation}
C_j(t)=\sum_{s\in\mathcal{S}(j)}\frac{D_{e,s}(t)\min\{1,a_{j,s}/L_s\}}{1+h_{j,s}}.
\end{equation}
Static multiplies current debt by a capped watermark advance, uses EDF fallback, and has no native guard. To isolate lookahead we substitute $B_j(t)$ in (5) and hold the fallback and guard fixed. We also apply FreshDebt's guard to SJF, EDF, MaxAge, and Static in a separate comparison.

Ten paired seeds vary service over the same arrival trace. Two-sided exact Wilcoxon signed-rank tests compare FreshDebt with five baselines, with Holm adjustment within each regime. For the burst FreshDebt/SJF ratio, we resample the ten seed pairs 100,000 times (random seed 2026) and report percentile 95\% limits on their geometric mean. Figure~\ref{fig:ifd} gives descriptive Student-$t$ intervals for each policy mean. A separate check uses eight equity price series from \texttt{Stocks.csv}~\cite{stocks}. Section~VI reports its release pattern and results.
\begin{table*}[!t]
\caption{Housing replay, ten-seed means at 180 minutes. Maximum wait starts at readiness and is censored at $T$ for queued tasks. Terminal counts unfinished tasks. Guards follow Table~\ref{tab:policy}.}
\label{tab:main}
\centering\footnotesize
\setlength{\tabcolsep}{5.5pt}
\begin{tabular}{l r r r r r r r r}
\toprule
 & \multicolumn{6}{c}{Bursty workload ($\rho=0.95$)} & \multicolumn{2}{c}{Sustained ($\rho=1.05$)}\\
\cmidrule(lr){2-7}\cmidrule(lr){8-9}
Policy & IFD & Viol. (\%) & Comp. (\%) & $\Delta$MAE (\%) & Max wait (min) & Terminal & IFD & Comp. (\%)\\
\midrule
FIFO & .148322 & 31.98 & 91.27 & 46.33 & 17.10 & 427.9 & .098947 & 91.56\\
SJF & .000934 & 1.31 & \textbf{96.48} & \textbf{1.43} & 104.73 & 172.5 & .005297 & 93.34\\
EDF & .018727 & 11.15 & 92.47 & 35.35 & 46.63 & 368.9 & .001906 & 90.83\\
MaxAge & .001390 & 2.04 & 95.11 & 3.25 & 40.32 & 239.8 & .001037 & 81.52\\
Static Debt/Cost & .001550 & 2.83 & 93.77 & 18.76 & 60.49 & 305.3 & .000677 & 90.59\\
FreshDebt & $4.165\times10^{-4}$ & \textbf{.86} & 96.39 & 1.45 & 59.70 & 176.8 & $4.159\times10^{-4}$ & 92.65\\
\bottomrule
\end{tabular}
\end{table*}
\section{Results}
\subsection{Debt under queue buildup}
\textit{RQ1.} At nominal load, all six base policies finish with zero debt. In the housing burst, each policy receives 683.56 units of service work on average and executes 630.69 by $T$. Finishing different mixes of cheap and expensive tasks gives different completion counts (Table~\ref{tab:main}).

\begin{figure}[!t]\centering\includegraphics[width=\linewidth]{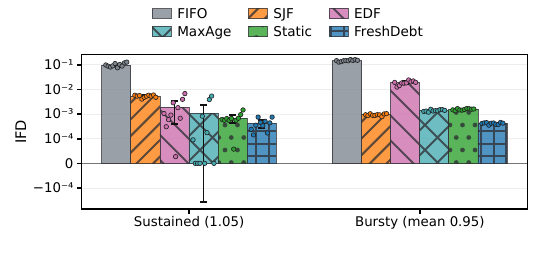}
\caption{Bars show ten-seed means and dots show individual runs. Whiskers are descriptive 95\% Student-$t$ intervals for each mean (9 df). VI-A bootstraps the paired ratio. The axis is linear within $\pm10^{-4}$ and logarithmic beyond. Five sustained MaxAge runs have zero debt and its lower interval limit is negative.}\label{fig:ifd}\end{figure}

FreshDebt beats base SJF on IFD for all ten seeds. The geometric mean paired ratio is 0.446 (95\% bootstrap interval 0.427--0.466, Holm-adjusted exact $p=0.0098$). With the guard enabled for both, SJF incurs IFD $9.17\times10^{-4}$ and FreshDebt incurs $4.165\times10^{-4}$, a 54.6\% reduction. At sustained load, its differences from MaxAge and Static are inconclusive (Fig.~\ref{fig:ifd}).

\subsection{What a dispatch score predicts}
\textit{RQ2.} Setting lookahead to zero raises mean burst IFD by 32.2\% at the same guard and fallback. Removing only the guard lowers IFD slightly, from $4.165\times10^{-4}$ to $4.08\times10^{-4}$, but raises mean maximum wait from 59.70 to 81.50 minutes.

For each dispatched task, we sum observed debt drops at same-version descendant commits by $T$. Shared ancestors can receive credit for the same commit. Across 47,272 dispatches the mean within-seed Spearman correlation with $B_j$ is 0.873, or 0.531 after removing the 43,900 jointly zero pairs. Of 2,950 positive benefits, 347 have no recorded drop, including 344 upstream cases. Another 422 zero benefits precede a positive drop. At $T$, 953 dispatches still have an unfinished descendant.

We also changed one decision per replay. In each seed and each 60-minute third, we sampled one unguarded dispatch uniformly from cases where SJF selected a strictly lower-$E_j$ task. We forced that choice once and then resumed FreshDebt on identical service draws. Of 30 substitutions, 24 increased whole-run IFD, five reduced it, and one changed it by less than $10^{-12}$. The median change was $+7.15\times10^{-7}$. The mean was $-8.64\times10^{-7}$ because the rarer SJF gains were larger.

A path-time variant sums estimated service along the cheapest path to each sink, including both endpoints. It omits queues and other join parents. Mean IFD falls to $3.61\times10^{-4}$, although the nonzero-pair correlation is 0.523.

\subsection{Sensitivity to targets, load, and structure}
\textit{RQ3.} Static leads at 0.5 and 0.75 times the default SLOs, FreshDebt at $1\times$. All three reach zero at $1.5\times$ and $2\times$ (Fig.~3b). Halving the targets raises guard use from 0.08\% to 1.43\% and cuts zero-benefit fallback from 93.7\% to 48.9\%.

With tight targets, projection wins with the native guard and loses without it (Fig.~3a). At fixed default guard thresholds, zero lookahead wins under either fallback (Table~\ref{tab:guard}).

In the burst-load sweep, Static leads at 0.75, FreshDebt at 0.80--1.00, and base SJF at 1.05--1.15 (Fig.~5a). Sustained load 1.05 gives a different ordering. Lookahead helps on the mixed and deep DAGs and loses on the weakly shared graph. Biasing only cost estimates gives FreshDebt IFDs of $(3.74$--$5.48)\times10^{-4}$, below SJF and Static throughout (Fig.~4). Median and 90th-percentile operator cost profiles preserve that ordering.

One, two, and four passes over the trace give IFD .000416, .000418, and .000444 at 180, 355, and 705 minutes. With $\bar d=3$, median dispatch cost grows from 34.7~$\mu$s for 16 tasks to 2.34~ms for 1,024. Across all 12 configurations, a linear fit to $|R|\bar d$ gives $R^2=0.95$ (Fig.~5b).

\begin{table}[!t]
\caption{Fixed Default-SLO Guard: Mean IFD. Current Uses Exact $B_j(t)$; Projected Uses $B_j(t+\hat c_j)$.}
\label{tab:guard}
\centering\footnotesize
\setlength{\tabcolsep}{4.1pt}
\begin{tabular}{l c c c c}
\toprule
Profile & Proj./SJF & Current/SJF & Proj./EDF & Current/EDF\\
\midrule
10/20/60 & .000416 & .000550 & .001942 & .002090\\
5/10/30 & .037684 & .036964 & .037905 & .034557\\
\bottomrule
\end{tabular}
\end{table}
\begin{figure*}[!t]\centering\includegraphics[width=.74\textwidth]{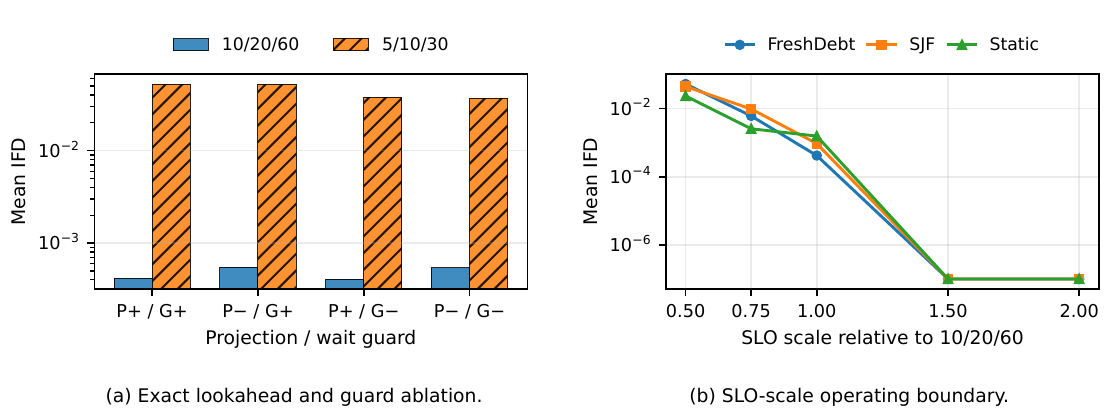}
\caption{Lookahead (P) and waiting guard (G). With P off, the score uses $B_j(t)$ and the same SJF fallback. Guard thresholds track the SLO in (a). In (b), zero debt is plotted at $10^{-7}$.}\label{fig:result3}\end{figure*}
\begin{figure*}[!b]\centering\includegraphics[width=.74\textwidth]{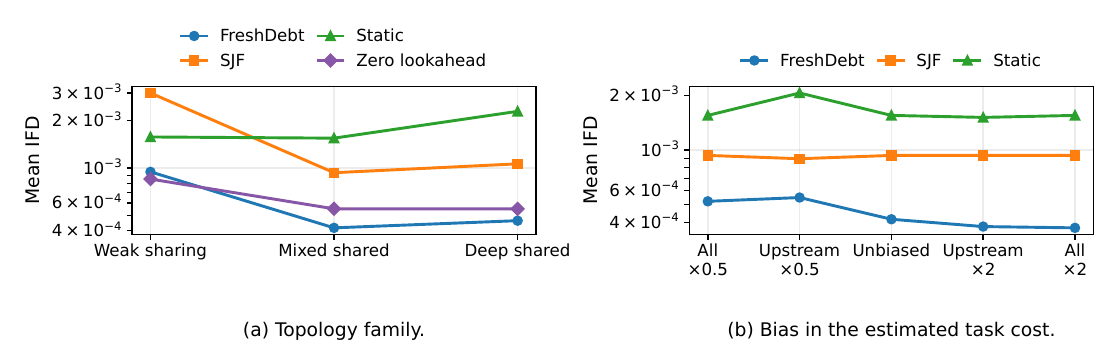}
\caption{Housing replay. Panel (a) varies sharing and includes the $B_j(t)$ control. Panel (b) scales cost estimates for all tasks or just upstream tasks. Realized service stays fixed.}\label{fig:result4}\end{figure*}
\begin{figure*}[!t]\centering\includegraphics[width=.74\textwidth]{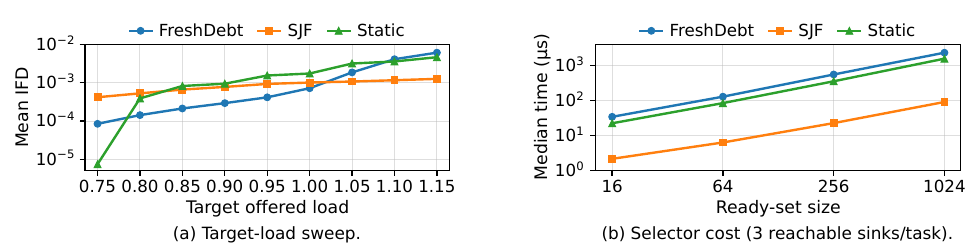}
\caption{Burst-load sweep (a) and selector timing at $\bar d=3$ (b). The fit to $|R|\bar d$ uses queue sizes 16, 64, 256, and 1,024 and sink counts 1, 2, and 3.}\label{fig:result5}\end{figure*}
\subsection{A switch based on recent load}
\textit{RQ3.} Can the load crossover in Fig.~5(a) guide dispatch? At each decision we summed estimated work released in the window $(t-20,t]$ minutes. Above 80 worker-minutes (four workers at capacity) we used SJF, otherwise FreshDebt. Both branches kept the same wait guard.

At burst loads 0.85, 0.95, and 1.10, this rule gave mean IFD .000664, .000917, and .012636. Fixed FreshDebt gave .000213, .000416, and .004137. The switch tracked guarded SJF (.000664, .000917, .012645) although only 30--44\% of dispatches took that branch. At 1.10 the guard itself raised fixed SJF from .001167 to .012645. The crossover for base SJF therefore gives a poor switching threshold for a guarded dispatcher.
\subsection{A second value trace and delayed arrivals}
\textit{RQ3.} We set task costs using eight monthly equity-price series from 2019--2021, each scaled by its ticker's 2018 median. The DAG, burst load and SLOs were fixed. We released roots together or added independent uniform delays of 0--2 minutes per ticker and version. Each seed paired delays and service across policies. FreshDebt beat SJF in ten of ten synchronous runs and eight of ten delayed runs. Upward rank favors long paths even when a short sink task is overdue. It incurred the most debt (Table~\ref{tab:transfer}).
\begin{table}[!t]
\caption{Mean burst IFD over ten seeds. Rank uses the longest estimated remaining path and the FreshDebt guard.}
\label{tab:transfer}\centering\footnotesize
\setlength{\tabcolsep}{3.5pt}
\begin{tabular}{lrrrr}
\toprule
Inputs / releases & FreshDebt & SJF & Static & Rank\\
\midrule
Housing / sync. & .0004165 & .0009343 & .001550 & .57393\\
Equities / sync. & .001041 & .001464 & .002412 & .42644\\
Equities / delayed & .001304 & .001616 & .002660 & .44237\\
\bottomrule
\end{tabular}
\end{table}
\section{Discussion}
Lookahead matters most just before a sink crosses its target. Once $u\ge m'_{e,s}+L_s$, both the old and candidate versions have reached the threshold. The debt drop in (4) becomes $(m'_{e,s}-m_{e,s})/L_s$ at every later evaluation time. Moving the clock forward then adds nothing to that sink's score. Static still weights it by overdue age. This gives current-debt scoring a way to distinguish severely overdue sinks under tight SLOs. Table~\ref{tab:guard} shows how the reversal also depends on the fallback and guard.

All default housing burst debt for FreshDebt and SJF accrued at the forecast sink. Its IFD fell from .002803 to .001249. Giving this sink any positive weight preserves the ordering when the other two sinks have zero debt. The mean paired forecast MAE difference (FreshDebt minus SJF) was 0.017 sales, with a descriptive 95\% paired $t$ interval of $[-0.054,0.088]$. The freshness gain alone gives no estimate of the application cost of an overdue minute~\cite{shisher2022}.

\section{Limitations}
Housing sales and equity prices supply observed values. Their main comparison uses the same seven operators, four identical workers, logical time, and a constructed service model. The second panel changes both the values and the number of entities. Random release delays test one departure from synchrony. Neither panel contains production queue logs. The housing seeds vary service on one trace, and only housing has a forecast-error evaluation. The SLOs were chosen for the replay. Their link to application loss has yet to be measured.

Selector times cover a local Python call. A Spark Structured Streaming or Flink deployment would also incur state access, serialization, and scheduling overhead~\cite{armbrust2018,carbone2017}. The replay neither measures those costs nor models retries or coalescing. The single-dispatch experiment samples disagreements with SJF and follows each to a finite horizon. It cannot validate the ranking of every ready pair. RALF remains an untested accuracy-aware system baseline.

\section{Conclusion}
A shared task can be worth starting before any output is overdue. In the default housing burst, evaluating debt at local completion improves on an otherwise identical current-time rule. That advantage weakens when targets already bind or little work is shared. The results support using lookahead to meet soft freshness targets in these conditions. They give no corresponding gain in housing forecast accuracy.

\section*{Acknowledgment}
The authors used ChatGPT (OpenAI) for language editing, manuscript revision and formatting, and assistance with the additional replay scripts and analysis. The authors take responsibility for the manuscript.

\section*{Conflict of Interest}
The authors declare that there is no conflict of interest regarding the publication of this paper.


\begin{thebibliography}{21}
\setlength{\itemsep}{0pt}
\setlength{\parskip}{0pt}
\bibitem{sculley2015} D. Sculley et al., ``Hidden technical debt in machine learning systems,'' in \emph{Advances in Neural Information Processing Systems}, vol. 28, 2015, pp. 2503--2511.
\bibitem{baylor2017} D. Baylor et al., ``TFX: A TensorFlow-based production-scale machine learning platform,'' in \emph{Proc. 23rd ACM SIGKDD Int. Conf. Knowledge Discovery and Data Mining}, 2017, pp. 1387--1395, doi: 10.1145/3097983.3098021.
\bibitem{polyzotis2018} N. Polyzotis, S. Roy, S. E. Whang, and M. Zinkevich, ``Data lifecycle challenges in production machine learning: A survey,'' \emph{ACM SIGMOD Record}, vol. 47, no. 2, pp. 17--28, Jun. 2018, doi: 10.1145/3299887.3299891.
\bibitem{liu2023} R. Liu et al., ``Optimizing data pipelines for machine learning in feature stores,'' \emph{Proc. VLDB Endowment}, vol. 16, no. 13, pp. 4230--4239, 2023, doi: 10.14778/3625054.3625060.
\bibitem{wooders2023} S. Wooders et al., ``RALF: Accuracy-aware scheduling for feature store maintenance,'' \emph{Proc. VLDB Endowment}, vol. 17, no. 3, pp. 563--576, 2023, doi: 10.14778/3632093.3632116.
\bibitem{golab2012} L. Golab, T. Johnson, and V. Shkapenyuk, ``Scalable scheduling of updates in streaming data warehouses,'' \emph{IEEE Trans. Knowl. Data Eng.}, vol. 24, no. 6, pp. 1092--1105, Jun. 2012, doi: 10.1109/TKDE.2011.45.
\bibitem{bateni2011} M. Bateni, L. Golab, M. Hajiaghayi, and H. Karloff, ``Scheduling to minimize staleness and stretch in real-time data warehouses,'' \emph{Theory Comput. Syst.}, vol. 49, no. 4, pp. 757--780, 2011.
\bibitem{kaul2012} S. Kaul, R. Yates, and M. Gruteser, ``Real-time status: How often should one update?'' in \emph{Proc. IEEE INFOCOM}, 2012, pp. 2731--2735, doi: 10.1109/INFCOM.2012.6195689.
\bibitem{yates2021} R. D. Yates et al., ``Age of information: An introduction and survey,'' \emph{IEEE J. Sel. Areas Commun.}, vol. 39, no. 5, pp. 1183--1210, 2021, doi: 10.1109/JSAC.2021.3065072.
\bibitem{liu1973} C. L. Liu and J. W. Layland, ``Scheduling algorithms for multiprogramming in a hard-real-time environment,'' \emph{J. ACM}, vol. 20, no. 1, pp. 46--61, 1973, doi: 10.1145/321738.321743.
\bibitem{topcuoglu2002} H. Topcuoglu, S. Hariri, and M.-Y. Wu, ``Performance-effective and low-complexity task scheduling for heterogeneous computing,'' \emph{IEEE Trans. Parallel Distrib. Syst.}, vol. 13, no. 3, pp. 260--274, 2002, doi: 10.1109/71.993206.
\bibitem{sheng2024} G. Sheng, J. Su, C. Huang, and C. Wu, ``MSPipe: Efficient temporal GNN training via staleness-aware pipeline,'' in \emph{Proc. 30th ACM SIGKDD Int. Conf. Knowledge Discovery and Data Mining}, 2024, pp. 2651--2662, doi: 10.1145/3637528.3671844.
\bibitem{hoffmann2026} J. L. C. Hoffmann and A. A. Fr\"ohlich, ``Ensuring data freshness in multi-rate task chains scheduling,'' arXiv:2603.09738, 2026.
\bibitem{akidau2015} T. Akidau et al., ``The Dataflow model: A practical approach to balancing correctness, latency, and cost in massive-scale, unbounded, out-of-order data processing,'' \emph{Proc. VLDB Endowment}, vol. 8, no. 12, pp. 1792--1803, 2015, doi: 10.14778/2824032.2824076.
\bibitem{wickham2026} H. Wickham, ``txhousing: Housing sales in Texas,'' \emph{ggplot2 Reference Documentation}. [Online]. Available: \url{https://ggplot2.tidyverse.org/reference/txhousing.html}. Accessed: Sep. 2026.
\bibitem{trerc2026} Texas Real Estate Research Center, ``Housing activity data,'' Texas A\&M University. [Online]. Available: \url{https://trerc.tamu.edu/data/housing-activity/}. Accessed: Sep. 2026.
\bibitem{pedregosa2011} F. Pedregosa et al., ``Scikit-learn: Machine learning in Python,'' \emph{J. Mach. Learn. Res.}, vol. 12, pp. 2825--2830, 2011.
\bibitem{stocks} Matplotlib Development Team, ``Stock prices over 32 years,'' Matplotlib Gallery, sample data \texttt{Stocks.csv}, sourced from Yahoo Finance. [Online]. Available: \url{https://matplotlib.org/stable/gallery/showcase/stock_prices.html}
\bibitem{shisher2022} M. K. C. Shisher and Y. Sun, ``How does data freshness affect real-time supervised learning?'' in \emph{Proc. ACM MobiHoc}, 2022, doi: 10.1145/3492866.3549711.
\bibitem{armbrust2018} M. Armbrust et al., ``Structured Streaming: A declarative API for real-time applications in Apache Spark,'' in \emph{Proc. ACM SIGMOD Int. Conf. Management of Data}, 2018, pp. 601--613, doi: 10.1145/3183713.3190664.
\bibitem{carbone2017} P. Carbone et al., ``State management in Apache Flink: Consistent stateful distributed stream processing,'' \emph{Proc. VLDB Endowment}, vol. 10, no. 12, pp. 1718--1729, 2017, doi: 10.14778/3137765.3137777.
\end{thebibliography}
\end{document}